%% file: root.tex
\documentclass[letterpaper, 10 pt, conference]{ieeeconf}  

\IEEEoverridecommandlockouts                              

\usepackage[T1]{fontenc}
\usepackage{amsmath}
\usepackage{amssymb}
\usepackage{xcolor}
\usepackage{soul}
\usepackage{booktabs}

\usepackage{tikz}
\newcommand*\Circled[1]{
	\tikz[baseline=(char.base)]{\node[
        shape=circle, draw=none,  thick, 
        fill=gray!40,inner sep=0.9pt] (char) 
    {\textcolor{black}{#1}}; 
}}

\title{\LARGE \bf
Learning Action-Conditioned World Model through Point Trajectory Forecasting
}

\author{Yuanbin Man and Miao Yin$^{\dagger}$
\\Department of Computer Science and Engineering, University of Texas at Arlington\\
{\tt\small \{yuanbin.man, miao.yin\}@uta.edu}
\thanks{$^{\dagger}$Corresponding author.}
}

\begin{document}

\maketitle
\thispagestyle{empty}
\pagestyle{empty}

\input{sec/abstract}

\input{sec/intro}

\input{sec/relw}

\input{sec/method}

\input{sec/exp}

\input{sec/cls}


\nocite{*}
\bibliographystyle{IEEEtran}
\bibliography{ref}

\end{document}

%% file: sec/abstract.tex
\begin{abstract}

Predicting how the dynamic world evolves in response to robotic actions is fundamental to policy learning and evaluation. In particular, accurate wrist-view prediction is essential for fine-gained manipulation. While recent video world models have explored joint prediction of external and wrist views, maintaining their geometric and temporal consistency remains challenging, as wrist-mounted cameras undergo continuous viewpoint changes during robotic manipulation, unlike fixed external cameras. Consequently, existing approaches often suffer from cross-view inconsistency, geometric drift, and blurry wrist-view predictions. To address these challenges, we propose an action-conditioned multi-view world model that jointly predicts future visual observations and 3D trajectories, explicitly modeling persistent 3D structure to enable geometrically and temporally consistent future state prediction. Specifically, we introduce a Mixture-of-Transformers (MoT) architecture that facilitates feature sharing and mutual information exchange between visual latent and 3D trajectory prediction. Furthermore, we integrate in-flight inference with diffusion forcing to enable efficient long-horizon autoregressive generation. Extensive experiments on the DROID dataset and our in-lab-collected dual-arm robotic manipulation dataset demonstrate that the proposed framework outperforms state-of-the-art world models by approximately 2.2 dB in PSNR and reduces 3D error by 38.9\%, highlighting its effectiveness in generating high-fidelity and geometrically consistent future observations.

\end{abstract}

%% file: sec/intro.tex
\section{INTRODUCTION}
Building generalist robot policies in diverse real-world environments is a long-standing goal of physical intelligence.
Vision-Language-Action (VLA) models have emerged as a promising paradigm for general-purpose robotic control, unifying visual perception, language understanding, and action prediction within a single policy framework.
However, collecting substantial expert demonstrations for robot learning at scale still remains costly. Recently, world models have gained traction in robotics research as a promising means of reducing costly real-world data collection. By conditioning visual generative models on historical observations and robot actions, these approaches learn an action-to-future mapping that predicts how the environment evolves under a given action sequence. 

To provide more complete scene coverage and capture interactions under occlusion and viewpoint changes, recent efforts have extended this paradigm to multi-view generation that includes external and wrist views. \textit{However, they still largely rely on visual fidelity objectives without explicit 3D geometric supervision, leading to inconsistent metric geometry across viewpoints and significantly degrading the performance of downstream robotic learning.} 

To address the incoherence across multiple-view generation, we introduce \textit{a 3D geometry-consistent world model that explicitly steers the multi-view generation with 3D trajectory-guided supervision with camera view-aware conditioning using a Mixture-of-Transformers (MoT) architecture.} Conditioning future state generation on versatile information, i.e., robot actions, per-pixel camera rays, and persistent reference frames, we augment a pretrained video diffusion transformer with a dedicated trajectory stream that exchanges information bidirectionally with video tokens, providing explicit geometric guidance for future states generation. To alleviate the computation costs, we propose the \textit{factorized view-time attention design} which alternates temporal blocks and spatial blocks across layers to fuse spatial and temporal information.
Finally, an in-flight denoising strategy that combines cached recent history with persistent multi-view references is adopted to enable efficient long-horizon autoregressive rollouts with bounded memory. 

Our core contributions are summarized as follows: 
\begin{itemize}

\item \textbf{Joint Video-Trajectory World Modeling.} We proposed an action-conditioned multi-view world model that jointly predicts future exocentric and wrist-view observations and per-view 3D point trajectories. A dedicated trajectory stream interacts bidirectionally with the video stream of a pretrained video diffusion transformer, enabling explicit geometric guidence for video generation while preserving the pretrained model's behavior at initialization.

\item \textbf{Geometry-Grounded Versatile Conditioning.} We condition each view on per-pixel camera rays in a shared robot-base coordinate frame and persistent multi-view reference frames, explicitly modeling wrist-camera motion while maintaining cross-view geometric consistency.

\item \textbf{Improved Multi-View Physical Plausibility.} Experiments on the DROID~\cite{khazatsky2024droid} dataset show that the proposed model outperforms existing action-conditioned world models, improving approximately 2.2 dB in PSNR and reducing 3D error by 38.9\% over Ctrl-World. 


\end{itemize}

%% file: sec/relw.tex
\section{RELATED WORK}

\textbf{Video World Models for Robotics.}
Large video generators have been adapted into action-conditioned simulators for decision making. UniSim~\cite{yang2023unisim} and UniPi~\cite{du2023learning} cast simulation and planning as conditional video generation, Genie~\cite{bruce2024genie} learns latent actions from unlabelled video, and Cosmos~\cite{agarwal2025cosmos} provides pretrained world foundation models for physical AI. For manipulation, IRASim~\cite{zhu2025irasim} conditions generation on end-effector trajectories, while Ctrl-World~\cite{guo2025ctrl} and Uranus~\cite{qin2026uranus} roll out several camera views, including a wrist-mounted camera, under low-level control. These systems adapt a pretrained image or video backbone. In contrast, we build on a compact diffusion model trained from scratch and study what conditioning information and sampler strategy are essential for multi-view prediction.

\textbf{Autoregressive and Streaming Video Diffusion.}
Long-horizon generation requires causal models that can be rolled out beyond the training clip. Diffusion Forcing~\cite{chen2024diffusion} trains with independent per-token noise levels, which permits history-conditioned rollout. Rolling Diffusion~\cite{liu2026rolling} and FIFO-Diffusion~\cite{kim2024fifo} denoise a sliding window of frames at staggered noise levels. CausVid~\cite{yin2025causvid} and Self Forcing~\cite{huang2026self} distill bidirectional generators into few-step causal ones and address the mismatch between training on real history and sampling on generated history. MiniWorld~\cite{zhao2026miniworld} shows that a streaming world model with persistent anchor frames and a sliding context can be trained from scratch at modest cost. Our model adopts this framework; our analysis of how the context length affects object retention in long rollouts complements it.

\textbf{Camera-Conditioned Multi-View Generation.}
Camera control in video diffusion is commonly achieved by injecting camera parameters, either as pose embeddings~\cite{wang2024motionctrl} or as per-pixel Pl\"ucker ray maps~\cite{he2024cameractrl}, a representation introduced for neural scene representations~\cite{sitzmann2021lfns}. Multi-view generators such as CAT3D~\cite{gao2024cat3d} , Turbo4DGen~\cite{man2026turbodgen}, and SynCamMaster~\cite{bai2025syncammaster} enforce consistency across viewpoints through cross-view attention. VPM~\cite{jeon2026learning} further explores camera-conditioned 4D 
world generation. Unlike conventional camera-controlled generation, robotic manipulation involves action-dependent viewpoint changes, particularly for wrist-mounted cameras rigidly attached to the end effector. To explicitly account for such dynamic viewpoints, we condition each view on calibrated per-pixel camera rays expressed in a shared robot coordinate frame. However, this requires reliable per-episode camera calibration, which is not consistently available in DROID~\cite{khazatsky2024droid}.

\textbf{3D Structure and Point Trajectories.}
Dense point tracking~\cite{doersch2023tapir, karaev2024cotracker, xiao2024spatialtracker} provides a compact description of scene motion, and several works use predicted tracks as an interface between video and control~\cite{zhou2026gem, bharadhwaj2024track2act}. Other world models predict geometry alongside appearance, for example RGB, depth and normals in TesserAct~\cite{zhen2025tesseract}. We use 3D point trajectories as auxiliary supervision during training, rather than as an additional output at inference.

%% file: sec/method.tex
\section{METHOD}
\begin{figure*}[t]
    \centering
    \includegraphics[width=0.95\linewidth]{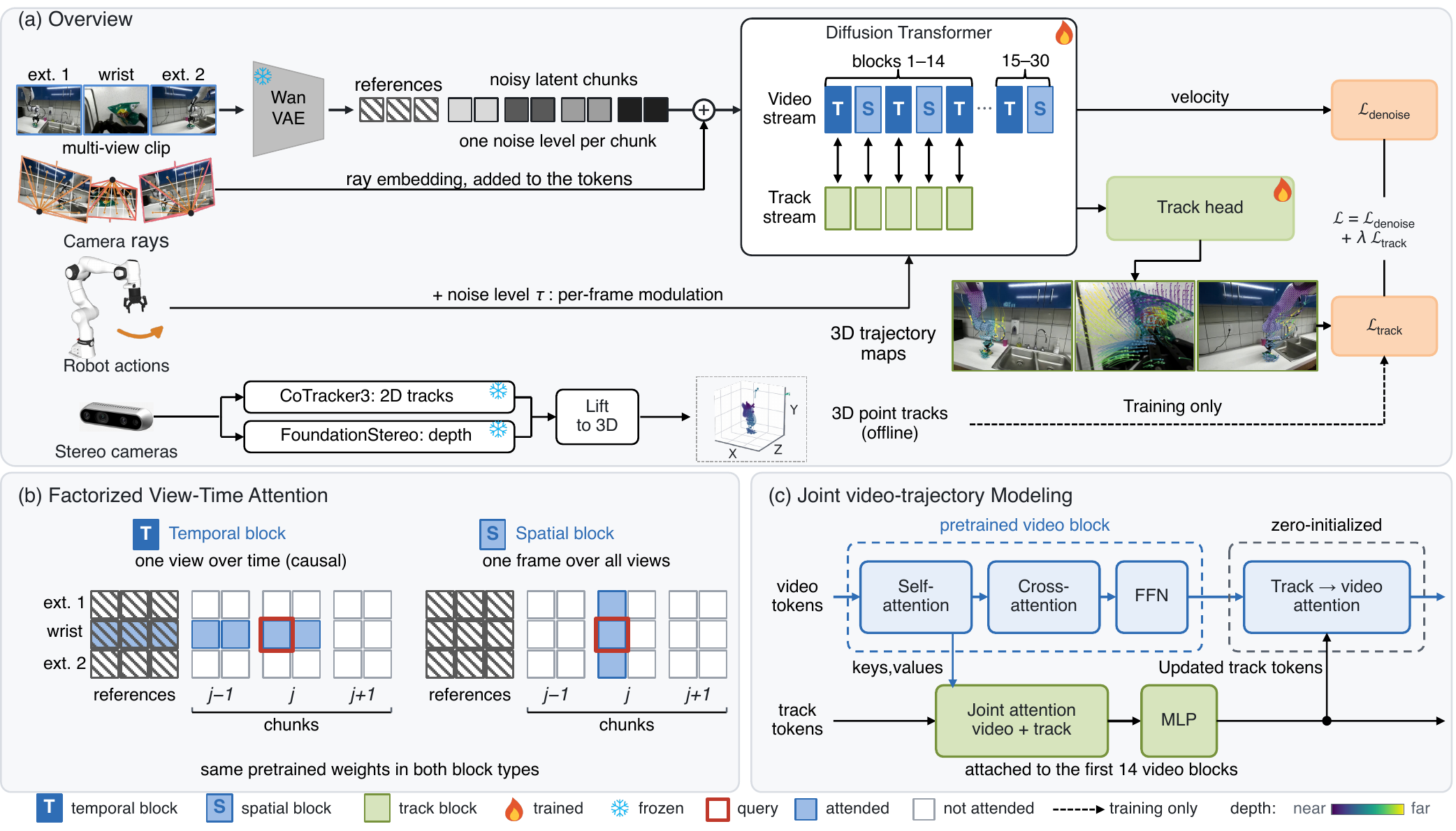}
    \caption{\textbf{(a)} Overview. Three-camera clips are encoded by the frozen Wan VAE and denoised by a diffusion transformer with alternating temporal (T) and spatial (S) blocks, conditioned on camera rays and robot actions. A track stream on the first 14 blocks predicts 3D trajectory maps, supervised during training only by CoTracker3 tracks lifted to 3D with FoundationStereo depth. \textbf{(b)} Multi-view and action/geometry conditioning attention. Temporal blocks attend within one view over time (causal); spatial blocks attend within one frame across views. \textbf{(c)} Joint video-trajectory modeling. Track tokens attend jointly over video and track tokens and feed back to the video stream through a zero-initialized attention layer.}
    \label{fig:arch}
\end{figure*}

In this section, we present the proposed a framework in Figure~\ref{fig:arch}, which comprises four components: \textbf{(i) Multi-View Latent Backbone.} A frozen video VAE encodes each view independently, while a pretrained video diffusion transformer is extended with alternating inter-view temporal and cross-view attention for synchronized multi-view prediction (Sec.~\ref{sec:backbone}). \textbf{(ii) Geometry-Aware Versatile Conditioning.} The model incorporates robot actions, calibrated per-pixel camera rays, and persistent multi-view reference frames (Sec.~\ref{sec:act-geo-cond}). \textbf{(iii) Joint Video-Trajectory Modeling.} A dedicated trajectory stream interacts bidirectionally with the video stream, enabling joint prediction of video and 3D point trajectories for geometry-guided generation. (Sec.~\ref{sec:vid_traj_modeling}). \textbf{(iv) Streaming Inference.} Long-horizon predictions are generated autoregressively in chunks, conditioned on persistent reference frames and a sliding window of recent chunks (Sec.~\ref{sec:inf}).


\subsection{Problem Formulation}
\label{sec:problem_formulation}

Our objective is to model the joint visual and 3D geometric dynamics under the interaction of actions, thereby improving the spatial consistency for downstream robotic learning. Given historical multi-view observations $\mathbf{I}_{\le t}$, persistent 3D points $\mathbf{P}_{\le t}$, robotic actions $\mathbf{A}_{t: t+T-1}$, and camera parameters $\mathbf{C}_{\le t + T}$, we formulate action-conditioned world modeling as learning the following joint predictive distribution:

\begin{equation}
\begin{aligned}
    p_\theta\big(
    &\mathbf{I}_{t+1:t+T}, \mathbf{P}_{t+1:t+T} \mid 
    &\mathbf{I}_{\leq t}, \mathbf{P}_{\leq t},
    \mathbf{A}_{t:t+T-1}, \mathbf{C}_{\le t+T}\big),
\end{aligned}
\end{equation}
where $\mathbf{I}_t = \{I_t^v\}_{v=1}^{V}$ denote multi-view RGB observations with $\mathbf{I}_t^v \in \mathbb{R}^{H \times W \times 3}$, and $\mathbf{P}_t = \{\mathbf{p}_t^i\}_{i=1}^{N}$ represents
persistent 3D points with $\mathbf{p}_t^i \in \mathbb{R}^3$. The action $\mathbf{a}_t \in \mathbb{R}^{d_a}$ governs the transition from time $t$ to $t+1$, while $\mathbf{C}_t = \{(\mathbf{K}_t^v, \mathbf{E}_t^v)\}_{v=1}^{V}$ specifies the camera intrinsics and extrinsics. Here, $V$, $N$, and $T$ denote the number of views, persistent
points, and prediction steps, respectively. Under causal action and camera conditioning, we factorize the joint distribution autoregressively:

\begin{equation}
    \prod_{k=t+1}^{t+T}
    p_\theta(\mathbf{I}_k, \mathbf{P}_k
    \mid \mathbf{I}_{<k}, \mathbf{P}_{<k},
    \mathbf{A}_{t:k-1}, \mathbf{C}_{\le t}).
\end{equation}
Unlike conventional video world models, our formulation explicitly couples visual evolution with persistent metric 3D dynamics alongside visual evolution, promoting geometric consistency across viewpoints and time.


\subsection{Multi-View Latent Backbone}
\label{sec:backbone}

\textbf{Per-view Latent Encoding.} Instead of treating images from all camera views as one tile image, we encode the views separately to guarantee that no convolution of the VAE mixes content across camera boundaries. Specifically, each video stream from camera view $v$ is encoded independently into the latent $\mathbf{Z}^{v} \in \mathbb{R}^{T \times C \times H \times W}$ by a frozen causal video VAE~\cite{wan2025} with $4\times$ temporal and $8\times$ spatial compression, the latent $\mathbf{Z}^{v}_t$ at view $v$ and time $t$ is then patchfied into visual tokens $\mathbf{X}^{v}_{t} \in \mathbb{R}^{P \times D}$, where $T$, $C$, $H$, $W$, $P$ and $D$ denote the video temporal length, number of channels, height, width of the latent representation, the number of tokens and the channel dimension, respectively. 


\textbf{Factorized View-Time Attention.} The denoiser $f_{\theta}$ is initialized from Wan2.1-I2V model~\cite{wan2025}, a pretrained text-to-video diffusion model.
Each block consists of self-attention followed by cross-attention and a feed-forward network.
However, a single self-attention over all $V\times T \times L$ tokens is costly and the computation complexity is $\mathcal{O}\big((V T L)^{2}\big)$. Therefore, we propose the \textit{factorized view-time attention design} following~\cite{qin2026uranus}: we alternate \textit{{temporal blocks}} and \textit{spatial blocks} across layers to fuse spatial and temporal information and substantially alleviate the computation costs. 

\begin{itemize}
  \item \emph{Temporal blocks} (at even depth) apply self-attention within
  each view across time, i.e.\ over $\{\mathbf{X}^{v}_{t}\}_{t=1}^{T}$ for a fixed $v$.
  They model the dynamics of one camera stream and use the positional
  encoding of the pretrained single-view model.
  \item \emph{Spatial blocks} (at odd depth) apply self-attention across
  views within one latent frame, i.e.\ over $\{\mathbf{X}^{v}_{t}\}_{v=1}^{V}$ for a
  fixed $t$. They exchange information between cameras and thereby couple the
  exterior and wrist-mounted views at every time step.
\end{itemize}

Our factorization strategy significantly reduces the computation complexity of attention operation from $\mathcal{O}\big((V T L)^{2}\big)$ to $\mathcal{O}\big(V(T L)^{2} + T(V L)^{2}\big)$.



\subsection{Geometry-Aware Versatile Conditioning}
\label{sec:act-geo-cond}
To model the effect of actions, the view location, and the initial scene, the backbone incorporates three complementary conditioning signals: the robot actions that are modulated into each transformer block following the AdaLN style, the camera rays that are added to the noisy latent at the input, and reference frames stored in memory. All layers introduced for conditioning are initialized to zero for stable training.


\textit{\Circled{1} Robot Action.} An action consists of the end-effector Cartesian pose and the gripper opening. We first normalize the action per dimension to $[-1, 1]$ using the 1st and 99th percentiles of the training set, and then four actions are concatenated into $\boldsymbol{a}_t \in \mathbb{R}^{28}$ for $t$-th latent frame. An action encoder with two MLP heads maps $\boldsymbol{a}_t$ to an embedding $\boldsymbol{e}_{t}$ and a modulation offset $\boldsymbol{m}_{t}$,

\begin{equation}
  \boldsymbol{e}_t \leftarrow \epsilon_t + \boldsymbol{e}_{t}, \qquad
  \boldsymbol{m}_t \leftarrow \textit{Proj}(\boldsymbol{e}_t) + \boldsymbol{m}_{t},
\end{equation}
where $\epsilon_t$ is the noise embedding of the pretrained model, and the projection $\textit{Proj}(\cdot)$ produces the modulation parameters of the transformer blocks. The actions thus act on every block and every token of the corresponding frame.


\textit{\Circled{2}{ Camera-Ray.}} We encode viewing geometry using per-pixel Pl\"ucker coordinates. Given camera intrinsics $\mathbf{K}$ and camera-to-world pose $(\mathbf{R}, \mathbf{o})$, the ray $\mathbf{r} = [\mathbf{m};\, \mathbf{d}] \in \mathbb{R}^{6}$ at pixel $(u, v)$ is defined as:

\begin{equation}
  \mathbf{d} = \mathbf{R}\,\frac{\mathbf{K}^{-1}[u,\,v,\,1]^{\top}}{\lVert \mathbf{K}^{-1}[u,\,v,\,1]^{\top}\rVert},
  \qquad \mathbf{m} = \mathbf{o} \times \mathbf{d},
  \label{eq:plucker}
\end{equation}
Expressing all rays in the robot-base frame establishes a shared geometry coordinator system and explicitly captures action-induced wrist-camera motion. Ray maps are patch-embedded with the same spatio-temporal stride as video tokens and added to them, together with learned view embeddings, to distinguish cameras in cross-view attention.

\textit{\Circled{3}{ All-camera Reference Frames.}} A wrist-mounted camera frequently observes regions that were not visible in its own first frame but are visible from the exterior cameras. Following~\cite{qin2026uranus}, we therefore give every view access to the initial observations of all cameras. The token stream of each view is preceded by reference frames from $V$ camera views, carrying the ray map and view embedding of the camera view and the null action (Sec.\ref{sec:inf}), so that the initial appearance of the entire scene remains available throughout a rollout.

\subsection{Joint Video-Trajectory Modeling.}
\label{sec:vid_traj_modeling}

Existing works simply capture visual appearance and lack explicit representations of persistent point identities and metric depth. Instead, we guarantee the spatial geometric consistency by predicting dense 3D point-trajectory maps jointly with the video in a Mixture-of-Transformers (MoT) manner~\cite{liang2025mixtureoftransformers}.

\textbf{MoT Track Stream.} The track stream operates at one-quarter of the video token resolution (i.e., $L/4 = 300$ tokens per view and latent frame), with width $d_{\mathrm{tr}}=384$. Track tokens $\mathbf{S} \in \mathbb{R}^{V \times T \times \frac{L}{4} \times d_{\text{tr}}}$ are initialized from learned queries and view embeddings without noise perturbations. Each of the first $B_{\text{tr}}=14$ backbone blocks is paired with a dedicated track block, enabling bidirectional interaction:

\begin{itemize}
    \item \emph{Video-conditioned track attention.} Track tokens jointly attend to cached video keys and values and current-chunk track tokens, following the backbone's spatio-temporal attention patterns (Sec.~\ref{sec:backbone}), which can be written as:
\begin{equation}
 \mathcal{A}_{s\leftarrow(x,s)} =  \mathbf{W}_o^s
  \mathrm{Attn}\big(
    \mathbf{Q}_{l-1}^s,
    [\mathbf{K}_l^x,\mathbf{K}_{l-1}^s],
    [\mathbf{V}_l^x,\mathbf{V}_{l-1}^s]
  \big).
  \label{eq:track_attn}
\end{equation}
    \item \emph{Trajectory-guided video generation.} Video tokens attend to updated track tokens within the same chunk or frame through a zero-initialized residual projection:
\begin{equation}
 \mathcal{A}_{x\leftarrow s} =   \mathbf{W}_o^x
  \mathrm{Attn}\big( \mathbf{Q}_l^x,\mathbf{K}_l^s,\mathbf{V}_l^s
  \big),
  \label{eq:video_from_track}
\end{equation}
\end{itemize}
where $\mathbf{Q}$, $\mathbf{K}$, and $\mathbf{V}$ denote the projected queries, keys, and values, with superscripts $x$ and $s$ identifying the video and track streams, respectively. $\mathbf{K}_l^x$ and $\mathbf{V}_l^x$ are reused from backbone self-attention, while the remaining projections are dedicated to the track block. Attention follows the corresponding spatio-temporal masks, and $[\cdot,\cdot]$ denotes token-wise concatenation. $\mathbf{W}_o^.$ is initialized to zero to preserve the pretrained backbone at initialization.

\textbf{3D Geometry-Guided Supervision.} We construct the trajectory maps $\mathbf{M}^{v}_{t} \in \mathbb{R}^{7 \times H/4 \times W/4}$ for latent frame at time $t$ and view $v$ with an occupancy mask $\mathbf{O}^{v}_{t} \in \{0, 1\}^{H/4 \times W/4}$ offline from dense point tracks~\cite{karaev2024cotracker} lifted to 3D with metric depth and stereo camera intrinsics~\cite{wen2025stereo}. Each tracked point is splatted onto its current pixel via  $z$-buffering, encoding its camera-frame 3D position, its initial pixel coordinates and depth for persistent identity, and a flag indicating late-entering points. 

A lightweight MLP maps track token to the trajectory map $\hat{\mathbf{M}}\in \mathbb{R}^{7 \times H/4 \times W/4} $ and an occupancy logit $\hat{\mathbf{O}}\in \mathbb{R}^{1 \times H/4 \times W/4}$. 
The trajectory channels are supervised only at pixels covered by a visible track, and the occupancy at all pixels:

\begin{equation}
 \mathcal{L}_{\text{track}} =
  \frac{ \sum_{t}\sum_{v}\mathbf{O}_{t}^{v}\,\lVert \hat{\mathbf{M}}_{t}^{v} - \mathbf{M}_{t}^{v} \rVert_2^2}{\sum_{t}\sum_{v} \mathbf{O}_{t}^{v}}
  + \lambda_{\text{o}}\,\mathcal{L}_\text{BCE}\big(\sigma(\hat{\mathbf{O}}),\, \mathbf{O}\big),
  \label{eq:track_loss}
\end{equation}
where $\mathbf{O}$ is the occupancy mask, $\sigma(\cdot)$ the activation function.

Overall, the model is trained with: $\mathcal{L} = \mathcal{L}_{\text{denoise}} + \lambda\,\mathcal{L}_{\text{track}}$, where $\lambda{=}0.5$ and $\lambda_{\mathrm{o}}{=}0.1$. Notably, the point tracks are used only as training targets; at inference the head is optional and is evaluated only when the trajectories are required.

\begin{figure}
    \centering
    \includegraphics[width=0.95\linewidth]{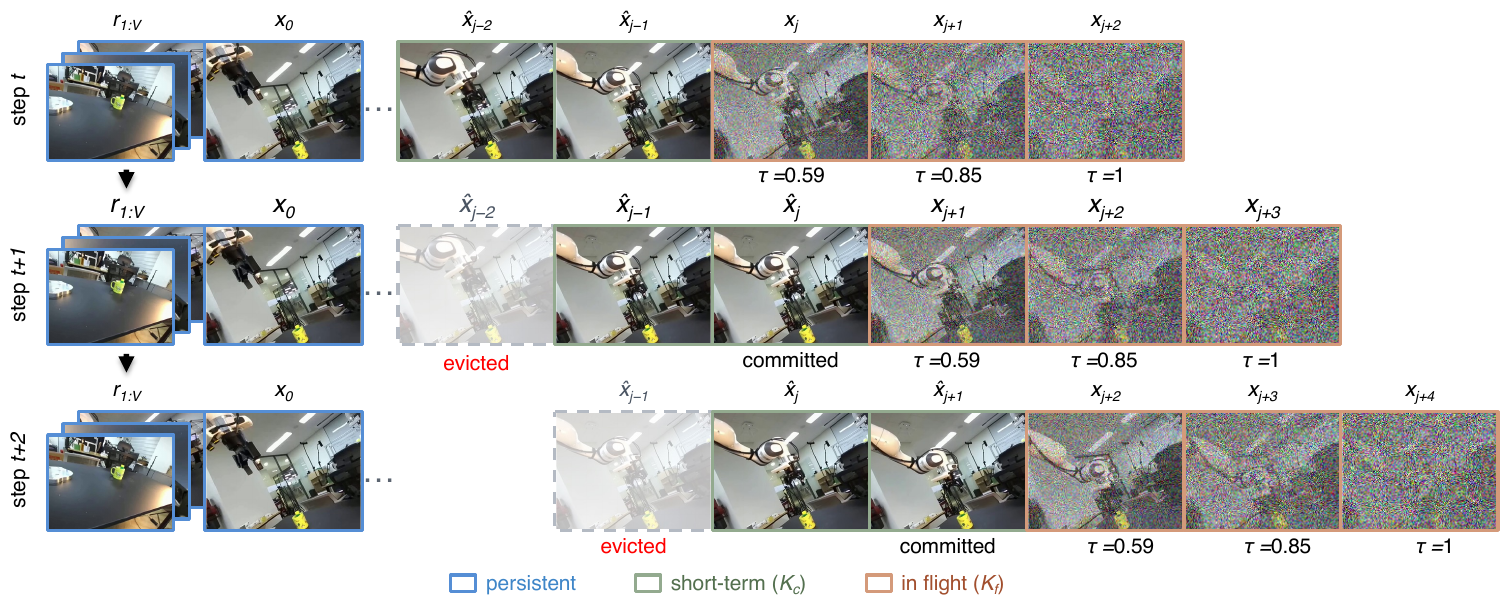}
    \caption{\textbf{In-flight denoising.} Every $n$ steps, the complete chunk is cached, the oldest cached chunk is evicted, and a new noise chunk is appended, while persistent memory remains unchanged.}
    \label{fig:in_flight}
\end{figure}

\subsection{Streaming Inference.}
\label{sec:inf}

During inference, the model receives the initial frame of every camera, the camera rays, and the future actions and generates the rollouts autoregressively, 
one chunk of $c{=}2$ latent frames (8 RGB frames) once. 
We adopt the streaming sampler of~\cite{zhao2026miniworld} and extend its context with multi-view reference frames with geometry conditioning as discussed in Sec.~\ref{sec:act-geo-cond}.

\begin{figure*}[t]
  \centering
  \includegraphics[width=\linewidth]{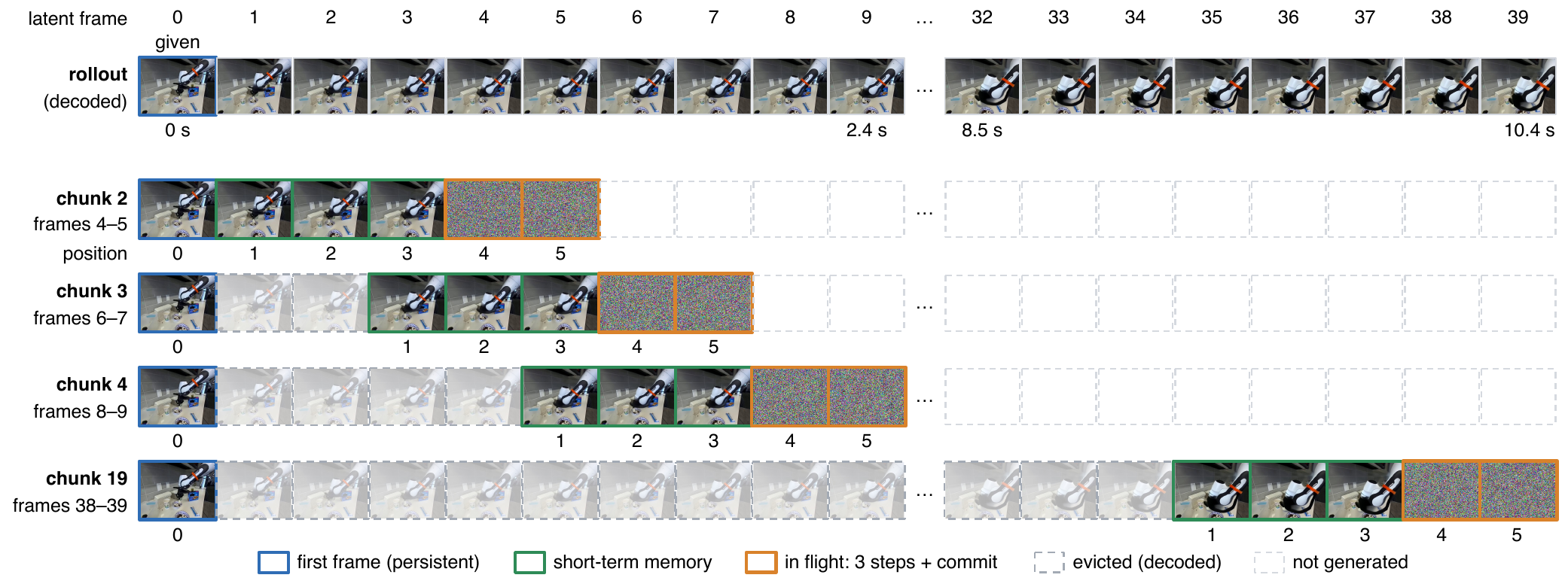}
  \caption{\textbf{Autoregressive Rollout.} Top: a 10-second rollout from one camera view. Bottom: attention windows at chunks 2, 3, 4, and 19 ($K_f{=}1$, $n{=}3$). The first frame is pinned, recent frames are cached, and older frames are evicted as new noisy chunks enter. Fixed attention positions ensure consistency with the training range.}
  \label{fig:rollout}
\end{figure*}


\textbf{Multi-Timescale Memory.}
\label{sec:inf:mem}
We propose the \textit{Multi-Timescale Memory} mechanism as follows: \underline{1)} persistent memory that includes the initial reference frames from all cameras and the first frame of the current view, which are retained throughout the rollout to anchor scene appearance, \underline{2)} recently completed chunks that are stored as attention keys and values in a fixed-size first-in-first-out (FIFO) cache, providing short-term temporal context without recomputing their representations, and \underline{3)} chunks currently undergoing denoising.  Within the active denoising window, block-causal temporal attention allows each chunk to attend to preceding chunks and itself, but not to subsequent chunks. Once a chunk completes denoising, its keys and values are committed to the cache, the oldest cached chunk is evicted when the cache is full, and a new noise chunk enters the active window. Therefore, the combined length of cached and in-flight chunks is bounded by the training clip length. 



\textbf{In-flight Denoising.}
\label{sec:inf:inflg_dns}
At inference as shown in Fig.~\ref{fig:in_flight}, a chunk enters the window as pure noise $\tau{=}1$ and is integrated to a clean latent with $N$ Euler steps.

\begin{equation}
    \mathbf{Z}(k+1) = \mathbf{Z}(k) + (\tau_k - \tau_{k+1})\,f_\theta\big(\mathbf{Z}(k), \tau_k\big),
\end{equation}
over the noise levels,
\begin{equation}
    \tau_k = \frac{s\,u_k}{1 + (s-1)\,u_k}, \qquad u_k = 1 - \frac{k}{N},
\end{equation}
where $k = 0, \cdots, N$ counts the denoising steps a chunk has completed and the shift $s$ allocates more steps to high noise levels. Following~\cite{zhao2026miniworld}, $K_f$ chunks are denoised jointly rather than one after another. A new chunk is admitted every $n$ step, so that the chunks in flight are staggered by $n$ steps: the $m$-th chunk in the window, $x_{j + m}$ has completed

\begin{equation}
  k_m = (K_f - 1 - m)\,n, \qquad m = 0,\dots,K_f-1,
  \label{eq:inflight}
\end{equation}
of its $N$ steps and is at noise level $\tau_{k_m}$.

\textbf{Autoregressive Rollout.} As shown in Fig.~\ref{fig:rollout}, a rollout starts from the persistent memory, which holds the given first frame of every camera, and proceeds in rounds of $n$ denoising steps, each applied to all chunks in flight and conditioned on their actions. After a round, the oldest chunk $\mathbf{Z}_j$ has completed its $N$ steps: it is evaluated once at $\tau{=}0$ to write its keys and values into the short-term memory and is committed, while the oldest cached chunk is evicted and the remaining cache entries are shifted in position, so that the attention window always spans the same positions as during training. A new chunk $\mathbf{Z}_{j+K_f}$ is then admitted as pure noise with the actions of its frames, and the next round begins. Committed chunks are decoded by the VAE as soon as they are complete. Each generated chunk thus costs $n$ joint denoising passes and one commit pass, and since the memory and the attention window have a fixed size, the cost per chunk is constant in the rollout length.

\begin{figure*}[t]
  \centering
  \includegraphics[width=\linewidth]{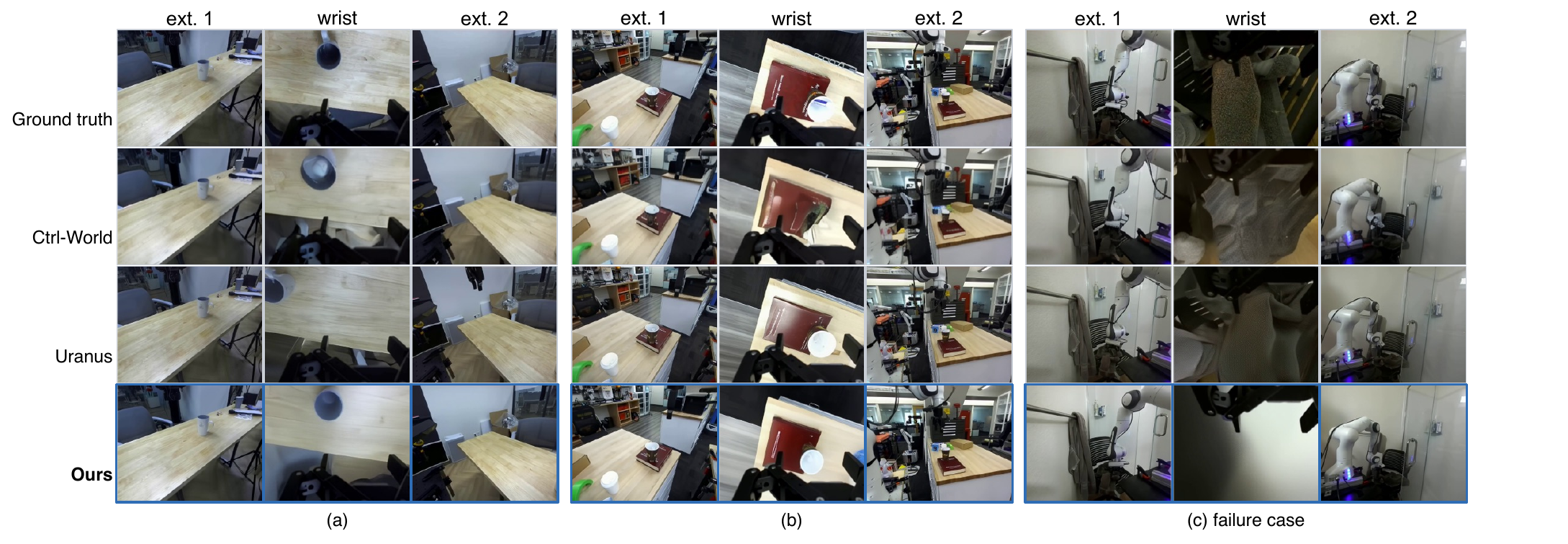}
  \caption{\textbf{Qualitative comparison.} We visualize the final frames of three rollouts across two external views and one wrist view. (a) and (b) Our model better preserves object geometry and spatial consistency, particularly in the wrist view. (c) A failure case  under rapid wrist-camera motion.}
  \label{fig:qual}
\end{figure*}

%% file: sec/exp.tex
\section{EXPERIMENTAL RESULTS}

\subsection{Experimental Setup}

\textbf{Dataset.} We trained on DROID~\cite{khazatsky2024droid} with its thress cameras (two exterior, one wrist) at $480 \times 640$ per view and 15\,Hz. For \emph{training}, we uses the 51{,}911 episodes with at least 125 frames. A training clip has 125 frames (8.3\,s), i.e.\ $T{=}32$ latent frames per view, starting at a random frame of the episode. The action of each frame is the 7-D end-effector Cartesian pose (6-D) and gripper position, normalised to the 1st-99th percentile range. The four actions covered by one latent frame are concatenated into a 28-D condition. Pl\"ucker camera rays are precomputed from the calibrated intrinsics and extrinsics. For \emph{evaluation}, we randomly select 256 episodes from 12 labs, each containing at least 157 frames, and sample a 157-frame clip (10.4\,s) from a random starting point. For fair comparison, all models receive the initial frame of each view and the recorded action sequence to generate the entire rollout. 3D metrics are computed on the subset of test clips with stereo recordings available for all three views.

\textbf{Implementation.} The backbone is initialized from Wan2.1-T2V-1.3B~\cite{wan2025}, while the action encoder, ray embedders, view embedding, and the track stream ($d_{\mathrm{tr}}{=}384$, $B_{\mathrm{tr}}{=}14$) are trained from scratch. The VAE remains frozen throughout training. We apply AdamW without weight decay, with learning rate $10^{-5}$ for the pretrained weights and $10^{-4}$ for newly introduced parameters, an EMA of $0.999$, and bfloat16 mixed precision. The model is trained for 28.3\,k steps on 32 NVIDIA GB200 GPUs with a global batch size of 32 clips. Noise levels are independently sampled for each chunk of $c{=}2$ latent frames from 200 discrete levels with a shift of $s{=}3$. For trajectory supervision, we set $\lambda{=}0.5$ and $\lambda_{\mathrm{o}}{=}0.1$, with trajectory annotations available for all the episodes.

\textbf{Inference and Metrics.} During inference, we use non-EMA weights without guidance and set $n{=}3$, $K_f{=}1$, and $K_c{=}7$. Given the initial observations from all three views and the recorded action sequence, our model generates a 157-frame (10.4\,s) rollout in approximately 75\,s on a single H100 GPU. We assess visual fidelity against the corresponding ground-truth observations using PSNR, SSIM, and LPIPS at 50 timestamps spaced 0.2\,s apart. Beyond conventional image-level metrics, we examine how well each method preserves the geometry and motion of manipulated objects. Specifically, we track a grid of points in both generated and ground-truth videos using CoTracker3~\cite{karaev2024cotracker} and evaluate four metrics over moving points: \emph{placement}, which measures metric position errors using depth estimated by FoundationStereo; \emph{shape}, which measures discrepancies in relative offsets between neighboring points; \emph{sharpness}, which compares image-gradient magnitudes against the ground truth; and \emph{3D error}, which measures discrepancies between 3D trajectories triangulated from the two external views. These track-based metrics are evaluated on the subset which stereo recordings are available across all three views.

\begin{figure*}
    \centering
    \includegraphics[width=0.95\linewidth]{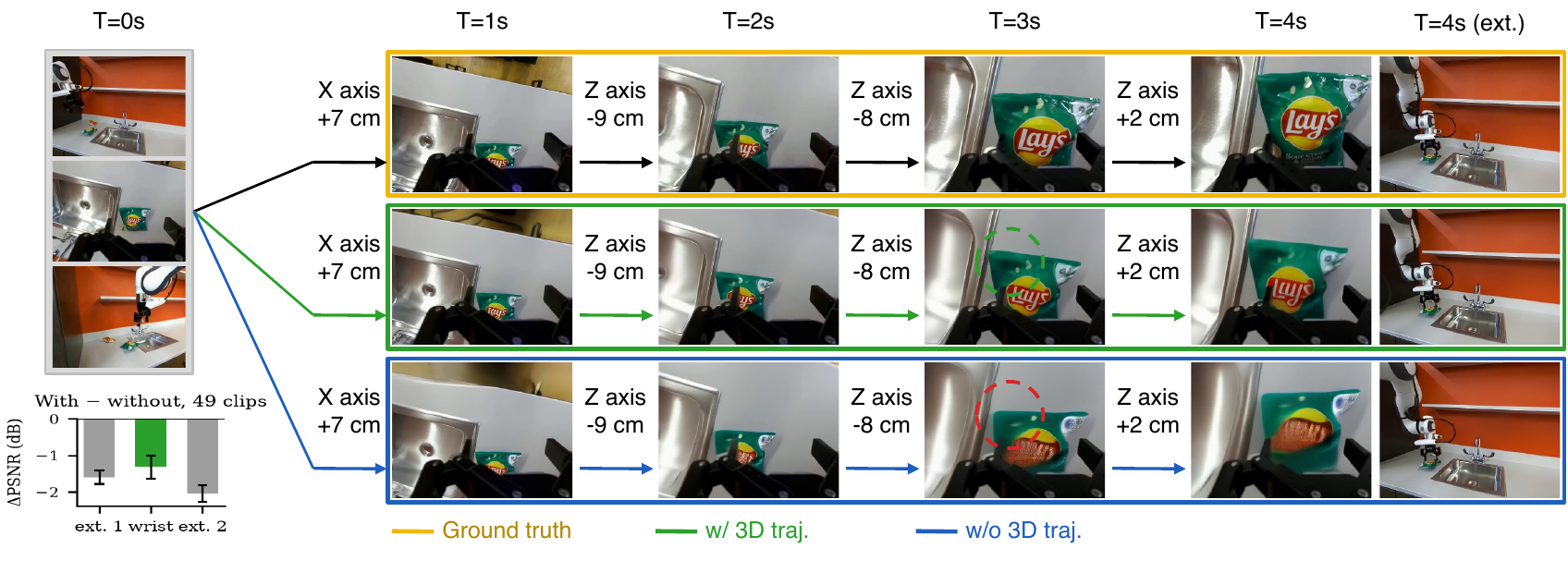}
    \caption{\textbf{Qualitative effect of the 3D trajectory stream.} Wrist-view rollouts with (green) and without (blue) the trajectory stream are compared against the ground truth (yellow). Arrows indicate dominant end-effector motion. The trajectory stream better preserves object shape and texture (dashed circles). Inset: per-view paired PSNR differences over 49 clips (4\,s rollouts). The selected example corresponds to the 84th percentile of wrist-view improvement.}
\label{fig:abl_traj}
    \label{fig:abl_traj}
\end{figure*}

\subsection{Baseline Comparison}

We compare with Ctrl-World~\cite{guo2025ctrl} and Uranus~\cite{qin2026uranus} on the testing episodes for which rollouts of all three methods are available. Every method receives the first frame of each camera and the recorded robot action, and is scored against its own ground truth.

\textbf{Quantitative Results.} Table~\ref{tab:avg} presents the quantitative comparison of our model with Ctrl-World~\cite{guo2025ctrl} and Uranus~\cite{qin2026uranus} over a 10\,s prediction horizon on 256 held-out DROID clips. Our model achieves the highest PSNR and SSIM of 24.94\,dB and 0.845, respectively, outperforming Uranus~\cite{qin2026uranus} (23.63\,dB and 0.823) and Ctrl-World~\cite{guo2025ctrl} (22.75\,dB and 0.777). These improvements are consistent across test clips, with PSNR gains of $2.19\pm0.12$\,dB over Ctrl-World~\cite{guo2025ctrl} and $1.31\pm0.09$\,dB over Uranus~\cite{qin2026uranus}, outperforming them on 234 and 216 of the 256 clips, respectively. The per-view results in Table~\ref{tab:views} further demonstrate consistent improvements in PSNR and SSIM across all three camera views, including the challenging wrist view, where continuous end-effector motion induces substantial viewpoint changes. In terms of perceptual quality, our model achieves the lowest LPIPS on both exterior views, while Uranus~\cite{qin2026uranus} obtains a lower view-averaged LPIPS due to its superior performance on the wrist view, as discussed below. Beyond visual fidelity, our model also exhibits improved geometric accuracy, as shown in Table~\ref{tab:geo}, reducing the 3D error of moving points to 0.66\,cm, compared with 0.75\,cm and 1.08\,cm for the baselines. These results demonstrate the effectiveness of our framework in preserving visual fidelity and spatial structure during action-conditioned multi-view prediction.

\input{tab/tab-1}

\input{tab/tab-2}

\input{tab/tab-3}

\textbf{Qualitative Results.} Fig.~\ref{fig:qual} shows the last frame of three rollouts. On the exterior view all methods stay close to the ground truth; Ctrl-Wolrd~\cite{guo2025ctrl} is visibly softer, while Uranus~\cite{qin2026uranus} and our model keep the scene sharp. The methods differ mainly on the wrist view. In (a), Ctrl-World~\cite{guo2025ctrl} deforms the mug and Uranus places it at the wrong posistion and adds a gripper in the second exterior view that is absent from the ground truth, whereas our model keeps both the shape and the position of the mug. In (b), Ctrl-World~\cite{guo2025ctrl}
 replaces the cup on the book with a different object, Uranus~\cite{qin2026uranus} and our model preserves it, ours with a slightly blurrier book but a better placement. (c) shows a failure case: when the wrist camera moves quickly to a region not visible in the first frame, Ctrl-World~\cite{guo2025ctrl} and Uranus~\cite{qin2026uranus} hallucinate plausible but incorrect content, and our model collapses to a nearly textureless image.
 
\subsection{Ablation Study}

We conduct ablation studies to assess the impact of three key design choices: temporal memory length, autoregressive sampling, and the 3D trajectory stream.

\input{tab/tab-4}
\textbf{Memory length.} Each chunk attends to the initial frame and the $K_c$ most recent chunks. As shown in Table~\ref{tab:memviews}, increasing $K_c$ from 2 to 7 improves prediction quality across all three views, with mean PSNR increasing from 24.81 to 24.94\,dB, SSIM from 0.843 to 0.845, and LPIPS decreasing from 0.113 to 0.112. Further increasing $K_c$ to 9 yields no additional improvement in the averaged metrics, indicating diminishing returns from extended temporal context. We therefore adopt $K_c{=}7$ to balance prediction quality and memory efficiency.

\textbf{Autoregressive Sampling.}
\begin{figure}
    \centering
    \includegraphics[width=0.95\linewidth]{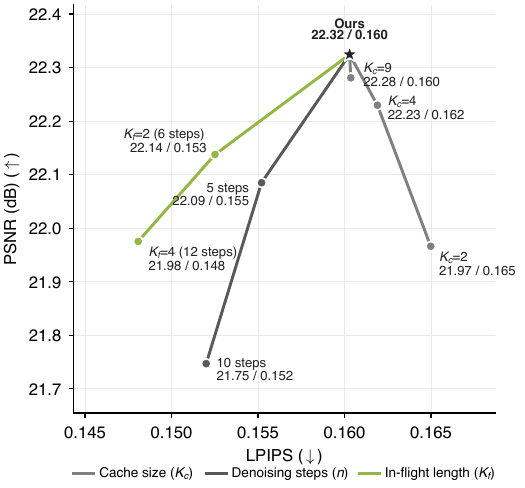}
    \caption{\textbf{Autoregressive sampling ablation.} PSNR-LPIPS trade-off across cache size $K_c$, denoising steps $n$, and in-flight length $K_f$. Each hyperparameter is varied independently, with $\bigstar$ indicating default configuration.}
    \label{abl:sampling}
\end{figure}
We independently vary three sampling hyperparameters around our default configuration ($K_c{=}7$, $K_f{=}1$, $n{=}3$), as shown in Fig.~\ref{abl:sampling}. Increasing the cache size $K_c$ from 2 to 7 improves PSNR by $0.36$\,dB and reduces LPIPS from $0.165$ to $0.160$, with negligible gains from further increasing $K_c$. Increasing the denoising steps $n$ from 3 to 10 reduces LPIPS from $0.160$ to $0.152$ but decreases PSNR by $0.58$\,dB, suggesting a perception-distortion trade-off. Increasing the in-flight length $K_f$ exhibits a similar trend but achieves a more favorable trade-off under comparable denoising budgets. Specifically, $K_f{=}4$ (12 steps) achieves $0.23$\,dB higher PSNR and $0.004$ lower LPIPS than sequential denoising with 10 steps. Overall, our default configuration achieves the highest PSNR with the fewest denoising steps, while increasing $K_f$ provides an effective alternative for improving perceptual quality.

\begin{figure}
    \centering
    \includegraphics[width=0.95\linewidth]{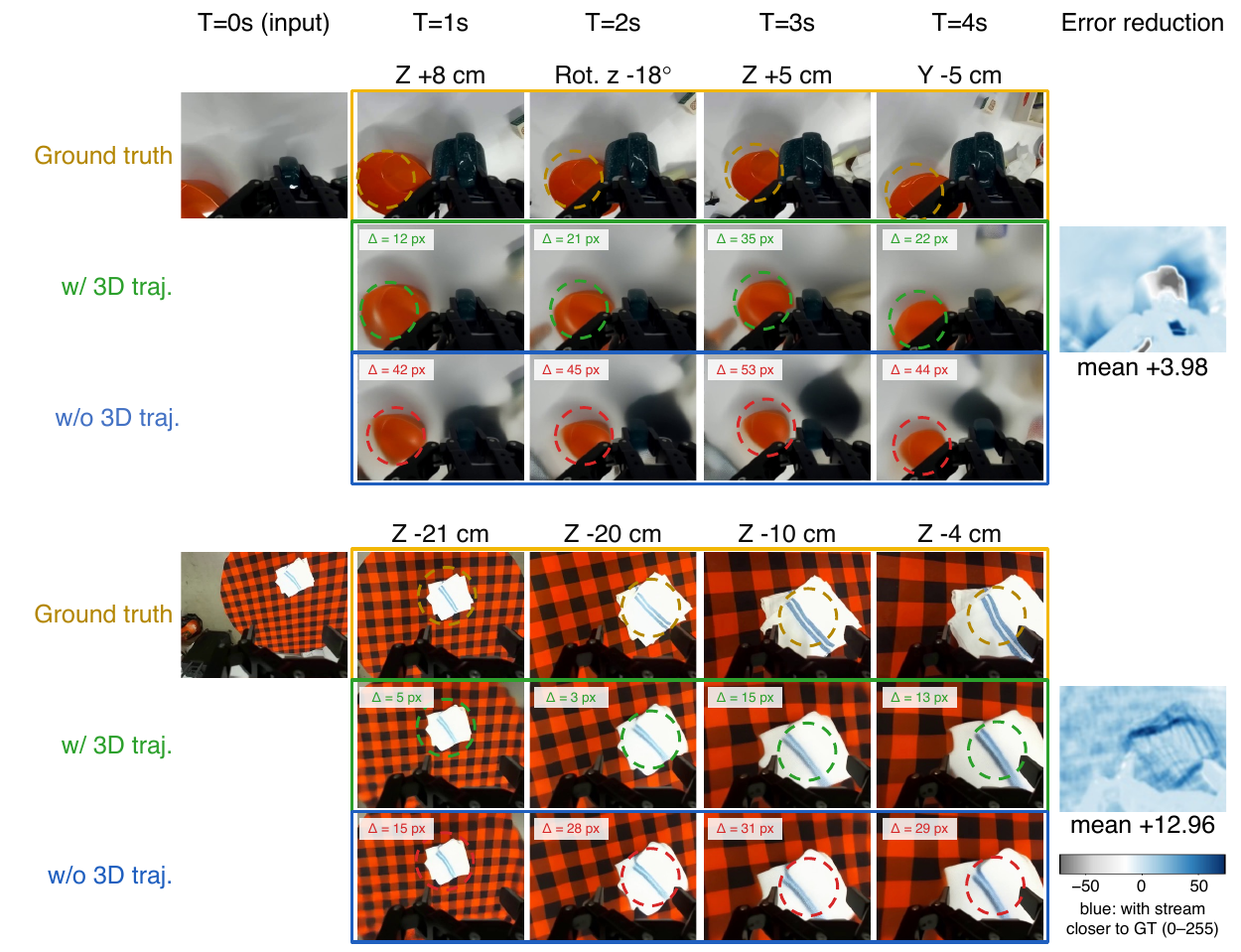}
    \caption{\textbf{Effect of the 3D trajectory stream on object placement.} Wrist-view predictions with (green) and without (blue) the trajectory stream are compared against the ground truth (yellow). Dashed circles highlight manipulation objects, with $\Delta$ denoting object-center error in pixels. Right: per-pixel error reduction over the clips (blue: improvement; grey: degradation).}
    \label{abl:tck_stream}
\end{figure}

\textbf{3D Trajectory Stream.} We ablate the 3D trajectory stream by fine-tuning two variants from the same initialization under identical training and inference settings. As illustrated in Fig.~\ref{abl:tck_stream}, incorporating the trajectory stream improves spatial alignment and object localization in wrist-view predictions under camera translation and rotation. Specifically, the stream reduces the average object localization error from 46.0 to 22.5 pixels and from 25.8 to 9.0 pixels in the two illustrated sequences, respectively. The error reduction maps further demonstrate improved pixel-level fidelity, particularly around manipulated objects. These results suggest that explicit 3D trajectory modeling facilitates spatially consistent prediction under dynamic viewpoints.

\begin{figure}
    \centering
    \includegraphics[width=0.95\linewidth]{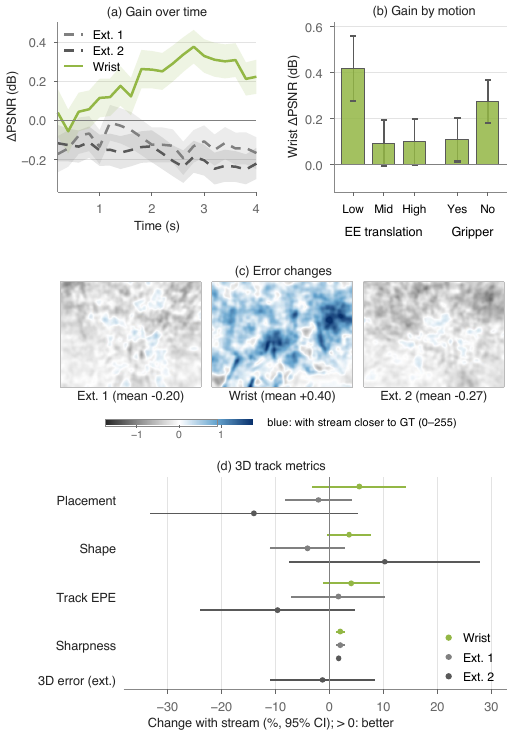}
    \caption{\textbf{Analysis of the 3D trajectory stream.} (a) Per-view PSNR gain over the test clips. (b) Wrist-view PSNR gain across end-effector motions and gripper states. (c) Spatial distribution of error reduction (blue: improvement; grey: degradation). (d) Relative improvement in geometric metrics on the stereo clips. \textit{Error bands and bars denote $\pm$1 s.e. in (a,b) and 95\% CI in (d).}}
    \label{fig:abl_traj_analysis}
\end{figure}

\subsection{World Model for Policy Improvement } 

\begin{figure}
    \centering
    \includegraphics[width=0.95\linewidth]{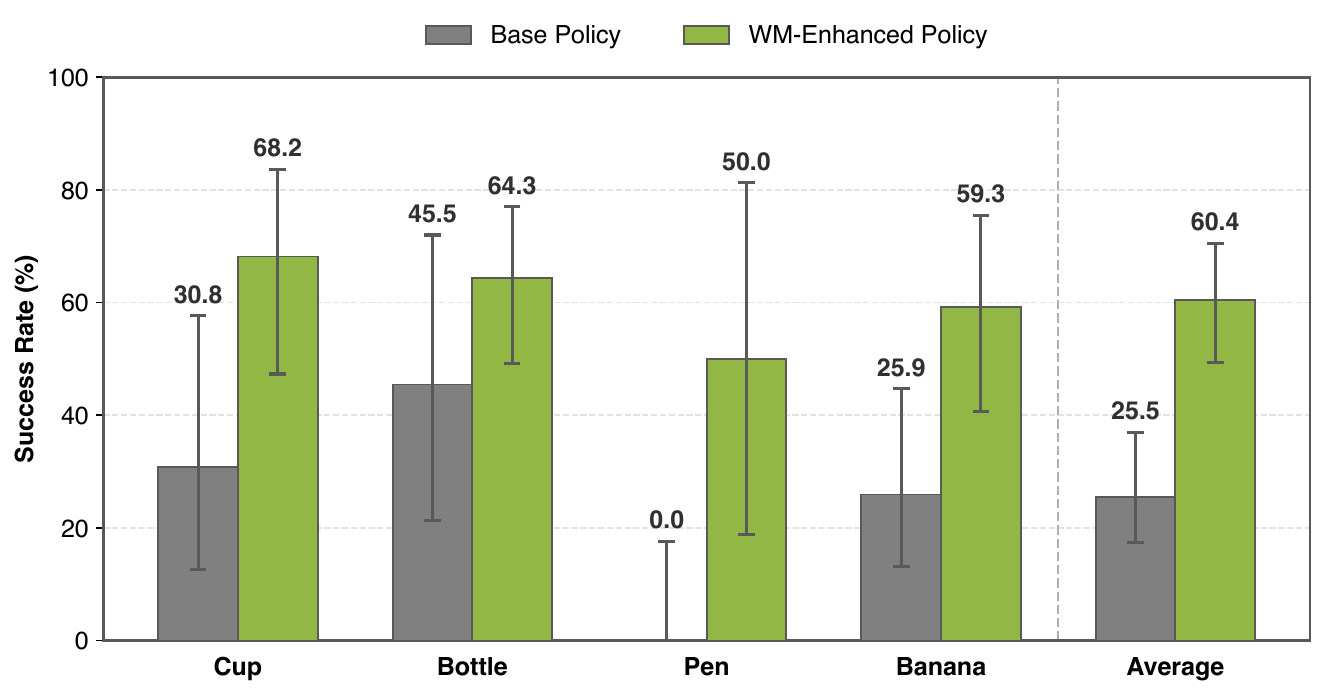}
    \caption{\textbf{World model for policy improvement.} Synthetic post-training increases the observed average pickup success rate from 25.5\% to 60.4\% across four real-world tasks. Error bars denote 95\% confidence intervals.}
    \label{fig:policy_imp}
\end{figure}

\textbf{Policy Post-Training with Synthesis Data.} We next investigate whether our three-view, action-conditioned world model can generate synthetic trajectories for improving the real-world manipulation capabilities of vision-language-action (VLA~\cite{brohan2023rt}) policies. Following Ctrl-World~\cite{guo2025ctrl}, we adopt the RoboTwin~\cite{chen2025robotwin} checkpoint of $\pi_{0.5}$ as our base policy and consider four object pickup tasks involving a cup, a bottle, a pen, and a banana. To encourage rollout diversity, we vary the initial robot configurations and paraphrase task instructions.

At each policy–world model interaction, we condition our world model on the first 15 predicted actions to generate synchronized observations from two external cameras and a wrist camera. The generated observations and updated robot state subsequently guide the next policy prediction, enabling closed-loop interactions within the world model. We repeat this process for five iterations, producing five-second synthetic trajectories.

We generate 400 trajectories per task and retain 25 successful candidates through kinematic screening and human-assisted visual assessment of grasping, lifting, and object retention. Finally, we fine-tune all parameters of $\pi_{0.5}$ on the resulting 100 synthetic trajectories for 5,000 optimization steps, with equal sampling across tasks. While real-world demonstrations are used for world model adaptation and rollout initialization, all action supervision for policy post-training is derived from synthetic trajectories.

\textbf{Real-World Results.} We evaluate the base and post-trained policies on a physical Piper~\cite{agilex_piper} robotic arm without invoking the world model during deployment. Across 400 labeled real-world pickup trials, the post-trained policies achieve higher observed success rates on all four objects.

Averaged equally across tasks as shown in Fig.~\ref{fig:policy_imp}, the observed success rate increases from 25.5\% to 60.4\%, representing an absolute difference of 34.9 percentage points. These preliminary results suggest that synthetic experiences generated by our world model can provide useful supervision for downstream policy improvement.

\begin{figure}
    \centering
    \includegraphics[width=0.95\linewidth]{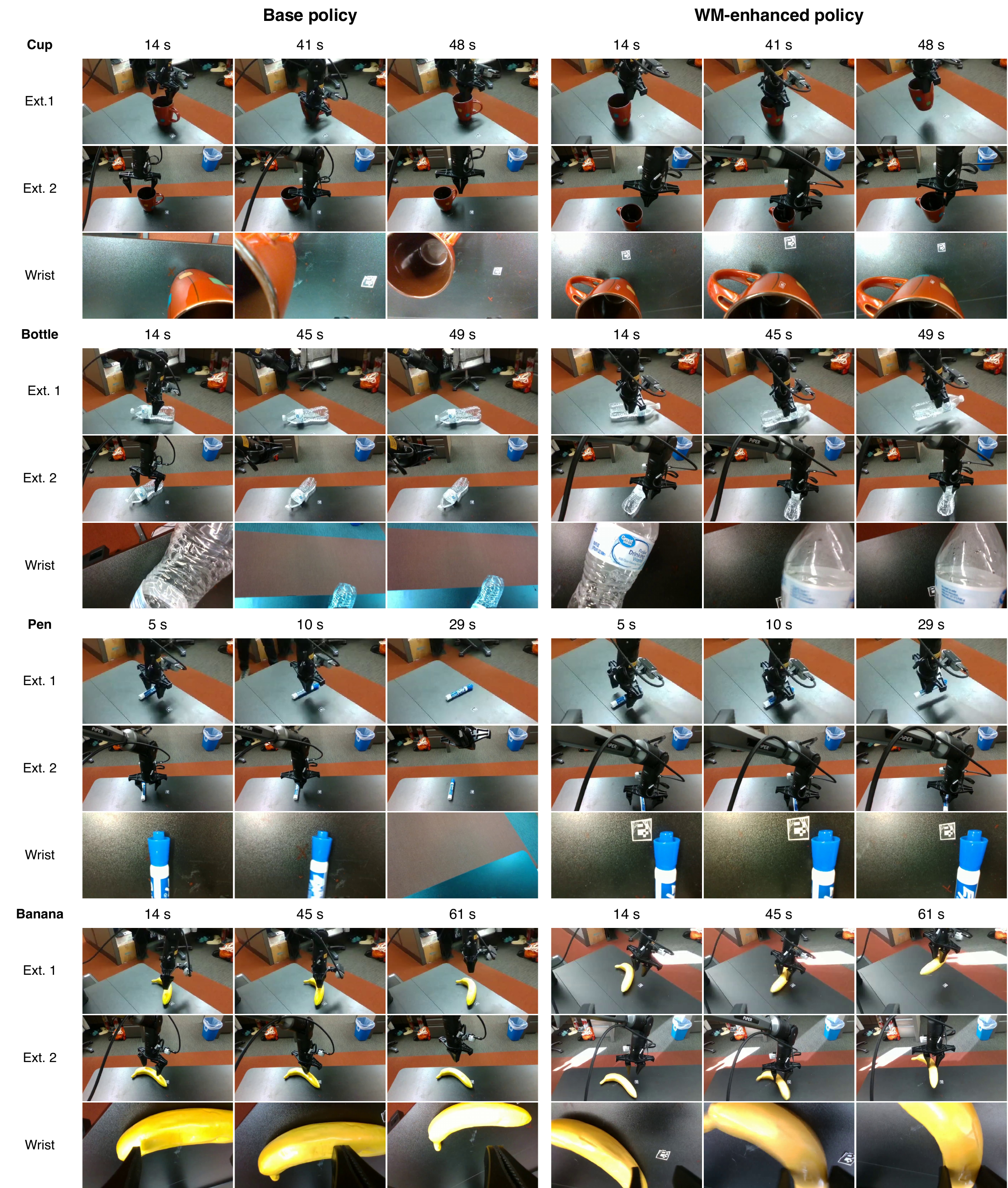}
    \caption{\textbf{Real-world improvement on Piper.} Synchronized three-view observations show selected failures of the base policy (left) and successful pickups after post-training with world-model-generated trajectories (right).}
    \label{fig:placeholder}
\end{figure}

%% file: tab/tab-1.tex
\begin{table}[t]
\centering
\caption{Quantitative comparison of multi-view world models on DROID~\cite{khazatsky2024droid}. PSNR, SSIM, and LPIPS are reported. Results are averaged over 3 camera views $\times$ 256 held-out episodes. Best in bold.}
\label{tab:avg}
\begin{tabular}{l cc c}
\toprule
 & \multicolumn{2}{c}{Computation-based} & Model-based \\
\cmidrule(lr){2-3}\cmidrule(lr){4-4}
Method & PSNR$\uparrow$ & SSIM$\uparrow$ & LPIPS$\downarrow$ \\
\midrule
Ctrl-World~\cite{guo2025ctrl} & 22.75 & 0.777 & 0.124 \\
Uranus~\cite{qin2026uranus} & 23.63 & 0.823 & \textbf{0.095} \\
Ours & \textbf{24.94} & \textbf{0.845} & 0.112 \\
\bottomrule
\end{tabular}
\end{table}

%% file: tab/tab-2.tex
\begin{table*}[t]
\centering
\caption{Per-view geometry quantitative comparison of world models on DROID~\cite{khazatsky2024droid}.
Results are reported separately for each camera view and averaged 
over 256 held-out test clips. Best in bold.}
\label{tab:views}
\begin{tabular}{l ccc ccc ccc}
\toprule
 & \multicolumn{6}{c}{Computation-based} & \multicolumn{3}{c}{Model-based} \\
\cmidrule(lr){2-7}\cmidrule(lr){8-10}
 & \multicolumn{3}{c}{PSNR$\uparrow$} & \multicolumn{3}{c}{SSIM$\uparrow$} & \multicolumn{3}{c}{LPIPS$\downarrow$} \\
\cmidrule(lr){2-4}\cmidrule(lr){5-7}\cmidrule(lr){8-10}
Method & ext.\,1 & wrist & ext.\,2 & ext.\,1 & wrist & ext.\,2 & ext.\,1 & wrist & ext.\,2 \\
\midrule
Ctrl-World~\cite{guo2025ctrl} & 23.65 & 20.86 & 23.75 & 0.817 & 0.698 & 0.817 & 0.080 & 0.209 & 0.083 \\
Uranus~\cite{qin2026uranus} & 25.07 & 20.67 & 25.15 & 0.891 & 0.686 & 0.891 & 0.045 & \textbf{0.194} & 0.046 \\
Ours & \textbf{26.74} & \textbf{21.20} & \textbf{26.88} & \textbf{0.912} & \textbf{0.713} & \textbf{0.910} & \textbf{0.043} & 0.247 & \textbf{0.045} \\
\bottomrule
\end{tabular}
\end{table*}

%% file: tab/tab-3.tex
\begin{table*}[t]
\centering
\caption{Quantitative comparison of geometric fidelity on DROID~\cite{khazatsky2024droid}. Placement, shape, sharpness, and 3D trajectory errors are evaluated on moving points across held-out clips with stereo recordings. Best in bold.}
\label{tab:geo}
\begin{tabular}{l ccc ccc ccc c}
\toprule
 & \multicolumn{3}{c}{Placement (cm)$\downarrow$} & \multicolumn{3}{c}{Shape (cm)$\downarrow$} & \multicolumn{3}{c}{Sharpness (\%)$\uparrow$} & 3D error (cm)$\downarrow$ \\
\cmidrule(lr){2-4}\cmidrule(lr){5-7}\cmidrule(lr){8-10}\cmidrule(lr){11-11}
Method & ext.\,1 & wrist & ext.\,2 & ext.\,1 & wrist & ext.\,2 & ext.\,1 & wrist & ext.\,2 & ext. \\
\midrule
\multicolumn{11}{l}{\emph{0.2--4\,s}} \\
Ctrl-World~\cite{guo2025ctrl} & 1.41 & 1.19 & 1.45 & 0.56 & 0.32 & 0.56 & 92 & \textbf{89} & 91 & 1.08 \\
Uranus~\cite{qin2026uranus} & 0.86 & \textbf{0.93} & \textbf{0.93} & \textbf{0.31} & \textbf{0.19} & \textbf{0.29} & 96 & 88 & 95 & 0.75 \\
Ours & \textbf{0.80} & 1.05 & 0.96 & 0.32 & 0.25 & 0.35 & \textbf{98} & 78 & \textbf{97} & \textbf{0.66} \\
\midrule
\multicolumn{11}{l}{\emph{0.2--10\,s}} \\
Ctrl-World~\cite{guo2025ctrl} & 1.39 & 1.16 & 1.44 & 0.57 & 0.29 & 0.56 & 92 & \textbf{83} & 91 & 1.05 \\
Uranus~\cite{qin2026uranus} & \textbf{1.08} & \textbf{0.97} & \textbf{1.11} & \textbf{0.33} & \textbf{0.19} & \textbf{0.31} & 91 & \textbf{83} & 91 & 0.87 \\
Ours & \textbf{1.08} & 1.27 & 1.15 & 0.35 & 0.26 & 0.37 & \textbf{97} & 70 & \textbf{96} & \textbf{0.78} \\
\bottomrule
\end{tabular}
\end{table*}

%% file: tab/tab-4.tex
\begin{table}[t]
\centering
\caption{\textbf{Ablation on memory length $K_c$}. PSNR is reported per view and averaged over the three views; SSIM and LPIPS are three-view averages. Best in \textbf{bold}.}
\label{tab:memviews}
\begin{tabular}{c cccc c c}
\toprule
 & \multicolumn{4}{c}{PSNR $\uparrow$} & SSIM $\uparrow$ & LPIPS $\downarrow$ \\
\cmidrule(lr){2-5}
$K_c$ & Ext.~1 & Wrist & Ext.~2 & Mean & Mean & Mean \\
\midrule
2 & 26.60 & 21.07 & 26.76 & 24.81 & 0.843 & 0.113 \\
4 & 26.69 & 21.13 & 26.88 & 24.90 & 0.844 & \textbf{0.112} \\
7 & \textbf{26.74} & \textbf{21.20} & 26.88 & \textbf{24.94} & \textbf{0.845} & \textbf{0.112} \\
9 & 26.71 & 21.17 & \textbf{26.90} & 24.93 & \textbf{0.845} & \textbf{0.112} \\
\bottomrule
\end{tabular}
\end{table}

%% file: sec/cls.tex
\section{CONCLUSIONS}

In this work, we presented an action-conditioned multi-view world model that jointly predicts future visual observations and 3D trajectories, enabling geometrically and temporally consistent predictions across external and wrist views. By explicitly modeling persistent 3D structure through a Mixture-of-Transformers architecture (MoT), our framework facilitates complementary information exchange between visual and geometric representations, mitigating cross-view inconsistency and geometric drift under continuous viewpoint changes. Furthermore, integrating in-flight inference with diffusion forcing enables efficient long-horizon autoregressive generation. Extensive experiments on DROID and our in-house dual-arm manipulation dataset demonstrate that our framework surpasses state-of-the-art world models by approximately 2.2~dB in PSNR and reduces 3D trajectory error by 38.9\%. These results highlight the importance of incorporating explicit 3D structure into video world models and their potential to support fine-grained robotic manipulation, policy learning, and evaluation.